\pdfoutput=1
\documentclass{article}
\usepackage[final,nonatbib]{neurips_2024}
\makeatletter\renewcommand{\@notice}{}\makeatother

\usepackage[utf8]{inputenc}
\usepackage[T1]{fontenc}
\usepackage{hyperref}
\usepackage{url}
\usepackage{booktabs}
\usepackage{amsfonts,amsmath}
\usepackage{nicefrac}
\usepackage{microtype}
\usepackage{xcolor}
\usepackage{graphicx}
\usepackage{multirow}
\usepackage{array}
\usepackage{enumitem}
\usepackage{tikz}
\usetikzlibrary{positioning,arrows.meta,fit,backgrounds}
\usepackage[font=small,labelfont=bf]{caption}

\hypersetup{colorlinks=true,linkcolor=blue!50!black,citecolor=blue!50!black,urlcolor=blue!50!black}
\setlist{itemsep=1pt,topsep=2pt,parsep=0pt,leftmargin=12pt}

\definecolor{cgen}{HTML}{2A78D6}
\definecolor{cfull}{HTML}{1BAF7A}
\definecolor{clora}{HTML}{E87BA4}
\definecolor{crsi}{HTML}{EB6834}

\newcommand{\piz}{$\pi_{0.5}$}
\newcommand{\sr}{SR}

\title{Mixture of Policies: Routing Generalist, Specialist,\\
and Self-Improving Policies for BEHAVIOR-1K 2026\\[6pt]
{\large\normalfont Ambarella Technical Report}}

\author{Wei Han \quad Zixuan Zhou \quad Guanglong Huang \quad Marco Orsingher\\
\textbf{Jiankun Li \quad Hengyang Lu}\\
Ambarella, Inc.}

\begin{document}
\maketitle

\begin{abstract}
We describe our solution to the 2026 BEHAVIOR-1K challenge: 100 long-horizon household tasks on the
R1Pro mobile manipulator in OmniGibson, half of them new this year. The solution is a per-task router
over three kinds of policies. (i) A \piz{} \emph{generalist} trained on all 100 tasks in two stages
(114k + 155k steps at batch 448) and driven stage by stage by a separately trained distributional
\emph{value model} that decides when a skill is done. (ii) Per-task \emph{specialists}, fine-tuned from
the generalist either with full parameters (51 tasks) or with LoRA (76 tasks); we compare both recipes
with the LoRA setup of EXPO-FT. (iii) \emph{Physical recursive self-improvement} (RSI), in which a coding
agent (Claude Code) reads replay buffers and human observations, writes task-and-motion-planning
wrappers around the frozen policy, runs the simulator and iterates, without any training. Per task we
route to the best of these sources on the public instances. Stepping through the hybrid ladder, the
success rate grows from 17.9\% (generalist only) to 22.8\% (+full SFT), 26.7\% (+LoRA) and, with RSI,
to the final routed submission: \textbf{30.4\% success} with a mean Q-score of 0.481. RSI alone lifts
its 15 tasks from 11 to 81 successes out of 150.
\end{abstract}

\section{Introduction}
BEHAVIOR-1K~\cite{li2024behavior} asks a single robot to carry out everyday activities such as
\emph{installing smoke detectors}, \emph{hanging pictures} or \emph{putting dishes away} in fully
interactive simulated homes. The 2026 edition doubles the 2025 benchmark to 100 tasks (tasks 0--49 are
from 2025, tasks 50--99 are new) and ships 20{,}000 teleoperated demonstrations (1{,}953 hours) on the
R1Pro: an omnidirectional base, a 4-joint torso, two 7-DoF arms with parallel grippers (a 23-D action)
and three RGB-D cameras (head and both wrists). Each task is scored on 10 public instances; an episode
succeeds only if every BDDL goal predicate holds before a timeout of $1.5\times$ the mean demonstration
length, and the Q-score is the fraction of goal predicates satisfied. Episodes last several minutes and
chain 4--71 annotated skills (median 17), so small errors compound and most tasks remain unsolved by
off-the-shelf policies: the 2025 winners reached a Q-score of 0.26 on 50 tasks~\cite{larchenko2025task,
bai2025comet}.

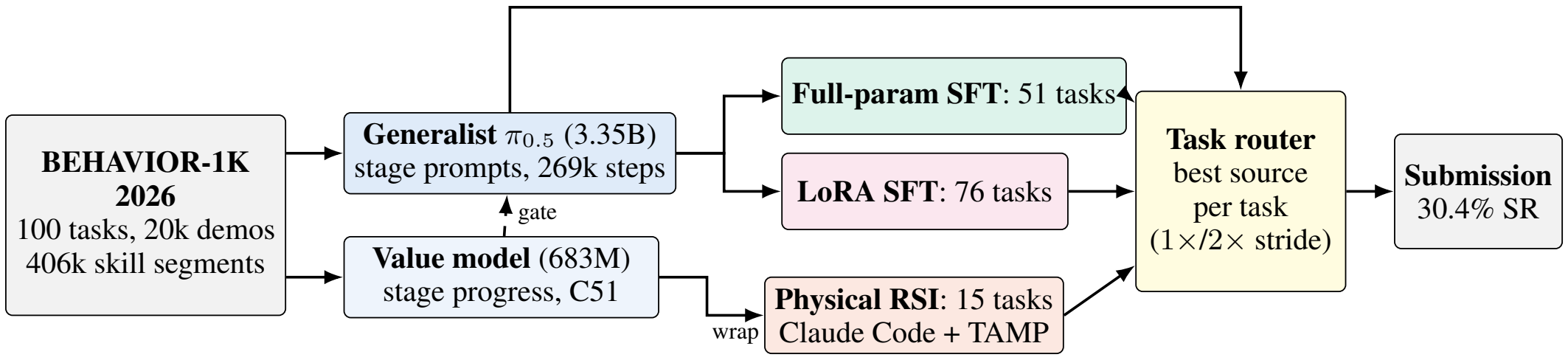
\begin{figure}[t]
\centering
\resizebox{\textwidth}{!}{%
\begin{tikzpicture}[
  font=\footnotesize,
  box/.style={draw, rounded corners=2pt, align=center, inner sep=3pt, minimum height=8mm},
  arr/.style={-{Latex[length=2mm]}, thick},
]
\node[box, fill=gray!10, minimum width=22mm, minimum height=21mm] (data) {\textbf{BEHAVIOR-1K}\\\textbf{2026}\\100 tasks, 20k demos\\406k skill segments};
\node[box, fill=cgen!15, right=6mm of data, yshift=6.5mm, minimum width=33mm] (gen) {\textbf{Generalist} \piz{} (3.35B)\\stage prompts, 269k steps};
\node[box, fill=cgen!8, right=6mm of data, yshift=-6.5mm, minimum width=33mm] (vm) {\textbf{Value model} (683M)\\stage progress, C51};
\node[box, fill=cfull!15, right=11mm of gen, yshift=6mm, minimum width=30mm] (full) {\textbf{Full-param SFT}: 51 tasks};
\node[box, fill=clora!18, right=11mm of gen, yshift=-4mm, minimum width=30mm] (lora) {\textbf{LoRA SFT}: 76 tasks};
\node[box, fill=crsi!15, right=11mm of vm, yshift=-4mm, minimum width=30mm] (rsi) {\textbf{Physical RSI}: 15 tasks\\Claude Code + TAMP};
\node[box, fill=yellow!15, right=7mm of lora, minimum width=22mm, minimum height=21mm] (router) {\textbf{Task router}\\best source\\per task\\($1\times$/$2\times$ stride)};
\node[box, fill=gray!10, right=5mm of router, minimum width=17mm, minimum height=12mm] (sub) {\textbf{Submission}\\30.4\% SR};
\draw[arr] (data.east |- gen) -- (gen);
\draw[arr] (data.east |- vm) -- (vm);
\draw[arr, dashed] (vm) -- node[right, font=\scriptsize]{gate} (gen);
\draw[arr] (gen.east) -- ++(5mm,0) |- (full.west);
\draw[arr] (gen.east) -- ++(5mm,0) |- (lora.west);
\draw[arr] (vm.east) -- ++(5mm,0) |- node[pos=0.75, below, font=\scriptsize]{wrap} (rsi.west);
\draw[arr] (full.east) -- (router);
\draw[arr] (lora.east) -- (router);
\draw[arr] (rsi.east) -- (router);
\draw[arr] (gen.north) -- ++(0,11mm) -| (router.north);
\draw[arr] (router) -- (sub);
\end{tikzpicture}}
\caption{Solution overview. The generalist and the value model are trained once on all tasks; the
specialists are fine-tuned from the generalist; RSI wraps the generalist (with its value-driven stage
gate) or a specialist in task-specific code written by a coding agent. Every source is evaluated on
the 10 public instances of each task at $1\times$ and $2\times$ action stride, and the router picks
the best one per task.}
\label{fig:overview}
\end{figure}

Our starting observation is that no single policy family wins everywhere
(Figure~\ref{fig:results}a). A multi-task generalist covers all tasks and shares skills across them,
a per-task specialist is sharper on its own task, and for the few tasks where every learned policy
keeps failing at the same physical step, a targeted program around the policy fixes what more data
would only slowly fix. We therefore build all three and route per task (Figure~\ref{fig:overview}):
\begin{itemize}
\item \textbf{Generalist} (\S\ref{sec:gen}): a 3.35B-parameter \piz{}~\cite{intelligence2025pi05}
trained on all 100 tasks with stage-level prompts, plus a 683M-parameter value model that drives the
stage prompt at inference (\S\ref{sec:vm}).
\item \textbf{Specialists} (\S\ref{sec:spec}): 51 full-parameter and 76 LoRA fine-tunes from the
generalist, run with a constant task prompt and no value model.
\item \textbf{Physical RSI} (\S\ref{sec:rsi}): a coding agent closes the loop between simulator
rollouts, diagnosis and code, using only RGB, depth and proprioception at inference.
\end{itemize}
The resulting hybrid solves 71 of 100 tasks at least once and 30 tasks at least half the time.

\section{Related Work}\label{sec:related}
\paragraph{Vision-language-action models.}
VLAs map images, language and proprioception to robot actions by fine-tuning vision-language
backbones on robot data: RT-1/RT-2~\cite{brohan2022rt1,zitkovich2023rt2}, Octo~\cite{team2024octo},
OpenVLA~\cite{kim2024openvla}, GR00T~N1~\cite{bjorck2025gr00t} and SmolVLA~\cite{shukor2025smolvla}.
The $\pi$ family~\cite{black2024pi0,intelligence2025pi05} adds a flow-matching~\cite{lipman2023flow}
action expert to a PaliGemma~\cite{beyer2024paligemma} backbone and predicts action chunks, an idea
popularised by ACT~\cite{zhao2023act} and Diffusion Policy~\cite{chi2023diffusion}; FAST~\cite{pertsch2025fast}
tokenises actions instead. \piz{} trains on hierarchical prompts with sub-task labels, which is the
interface we use for stage prompting. In the 2025 BEHAVIOR challenge both top teams fine-tuned
\piz{}: the winners adapted it per task with custom attention and correlated noise~\cite{larchenko2025task},
and Comet released a 50-task checkpoint~\cite{bai2025comet} that initialises our generalist.

\paragraph{World action models.}
A second line learns dynamics jointly with actions. UniPi~\cite{du2023unipi} plans in video space and
inverts frames to actions; GR-1/GR-2~\cite{wu2024gr1,cheang2024gr2} and Video Prediction
Policy~\cite{hu2024vpp} pre-train on video generation; UVA~\cite{li2025uva} and
WorldVLA~\cite{cen2025worldvla} decode video and actions from one latent. Large world
models~\cite{bruce2024genie,agarwal2025cosmos} and latent predictive models such as
V-JEPA~2~\cite{assran2025vjepa2} or DreamerV3~\cite{hafner2023dreamerv3} make imagined rollouts
cheap. We do not train a world model, but \S\ref{sec:lim} argues it is the most promising way around
the simulator's speed limit for RL.

\paragraph{Value models and RL for VLAs.}
Progress and value estimates from video, such as VIP/LIV~\cite{ma2023vip,ma2023liv} and
GVL~\cite{ma2024gvl}, provide dense signals without rewards. $\pi^*_{0.6}$ with RECAP~\cite{pi2025recap}
trains a distributional value model and conditions the policy on advantages. Online methods steer or
edit a frozen VLA: DSRL~\cite{wagenmaker2025dsrl} acts in the noise space, HIL-SERL~\cite{luo2024hilserl}
adds human corrections, EXPO~\cite{dong2025expo} and EXPO-FT~\cite{dong2026expoft} combine an edit policy
with Q-guided best-of-$N$ chunk selection on top of a LoRA-tuned \piz{}, and RLT~\cite{xu2026rlt} trains
a small actor-critic on an ``RL token'' read out from the frozen VLA. Our value model follows the
distributional C51~\cite{bellemare2017c51} head of RECAP but predicts \emph{stage} progress and is used
as a stage driver rather than for policy improvement.

\paragraph{Physical recursive self-improvement.}
LLMs that write and revise code have been used as robot policies (Code as Policies~\cite{liang2023cap},
VoxPoser~\cite{huang2023voxposer}), skill libraries (Voyager~\cite{wang2023voyager}), reward
designers (Eureka~\cite{ma2024eureka}) and self-reflecting agents (Reflexion~\cite{shinn2023reflexion});
AlphaEvolve~\cite{novikov2025alphaevolve} and the Darwin G\"odel Machine~\cite{zhang2025dgm} iterate
code against an evaluator. Classical TAMP~\cite{garrett2020pddlstream,garrett2021tamp} supplies the
primitives such agents compose. We put a general coding agent, Claude Code~\cite{anthropic2025claudecode},
in an evaluate--diagnose--edit loop around a learned VLA in a physics simulator, so the ``self'' being
improved is the full robot system rather than the network weights.

\section{Method}
\subsection{Generalist: \piz{} on 100 tasks}\label{sec:gen}
\paragraph{Data and prompts.} We converted the 2026 dataset into a stage-annotated corpus: each
episode is cut at its 406k skill-segment boundaries, and every frame is turned into a training anchor
at 10\,Hz with the prompt ``\texttt{Task ID: $k$, Skill Stage ID: $s$, Skill Name: <skill>}''. All
stages of all episodes are kept (69.4M anchors), and episodes are split whole into train and held-out
sets. The policy predicts 32-step action chunks over the 23-D action from three 224\,px views and the
61-D proprioceptive state.

\paragraph{Two-stage training.} Stage 1 starts from the Comet 50-task checkpoint~\cite{bai2025comet} and
trains for 114k steps at batch 448 on 28 A100 GPUs with peak learning rate $10^{-5}$ (128.5\,h). Stage 2
continues from step 113{,}999 at $2.5\times10^{-6}$ for one epoch over train+held-out data (155k steps,
Oct.~1--8). Table~\ref{tab:config} lists the settings; we refer to the two checkpoints as
\emph{Pretrain} and \emph{SFT}.

\paragraph{Inference harness.} The policy server replans every 16 of the 32 predicted actions. The
stage prompt is advanced by the value model (\S\ref{sec:vm}). Because the timeout is tight and
demonstrations are slow, we also run every policy with a $2\times$ \emph{stride}: each 32-step chunk is
merged into 16 executed steps by summing consecutive base-velocity pairs (clipped to 0.75\,m/s and
1.0\,rad/s and rate-limited to 0.10\,m/s and 0.15\,rad/s per step), keeping the later target of each
arm/torso pair, and preserving any gripper open/close event in the pair.

\begin{table}[t]
\centering\small
\caption{Training configuration of the generalist stages and the value model.}
\label{tab:config}
\setlength{\tabcolsep}{4pt}
\begin{tabular}{lccc}
\toprule
 & Generalist stage 1 & Generalist stage 2 & Value model (vm100v2) \\
\midrule
Init / backbone & Comet pt50 \piz{} (3.35B) & stage 1, step 113{,}999 & SigLIP (frozen) + Gemma3-270M \\
Data & 100 tasks, train split & train + held-out & successful demos only \\
Steps $\times$ batch & 114k $\times$ 448 & 155k $\times$ 448 & 1.648M $\times$ 40 \\
Peak LR & $1\times10^{-5}$ & $2.5\times10^{-6}$ & $2.5\times10^{-5}\to2.5\times10^{-6}$ \\
Hardware / time & 28 A100, 128.5\,h & 28 A100, $\approx$155\,h & 4 A100, 4.5 days \\
Loss start $\to$ end & 0.0127 $\to$ 0.0054 & 0.0051 $\to$ 0.0049 & val MAE 0.089 (best 0.088) \\
\bottomrule
\end{tabular}
\end{table}

\subsection{Value model and stage driver}\label{sec:vm}
\paragraph{Model.} The value model encodes the three camera views with a frozen SigLIP-So400m/14
encoder~\cite{zhai2023siglip} (768 tokens), projects them to a Gemma3-270M~\cite{team2025gemma3}
language model (1152$\to$640) together with the same stage prompt as the policy (character-identical,
$\le$96 tokens), and reads out a C51 distribution over 201 atoms on $[0,1]$; its expectation is the
predicted progress. The label is the elapsed fraction of the current stage, so the model learns
``how far through this skill am I'' from successful demonstrations. It has 683M parameters, of which
270M are trained (AdamW, EMA 0.99).

\paragraph{Stage driver.} During a rollout the value model is queried every 16 steps and smoothed with
an EMA ($\alpha=0.5$). A stage is declared done when the smoothed value exceeds a per-stage threshold
for two consecutive queries (dwell 2) and the stage has run at least 128 steps. Thresholds are fitted
per stage on held-out traces (2{,}016 stages, default 0.75, median 0.80, range 0.5--0.95, 24\% above
0.9). A backstop advances the stage after $3\times$ its reference length, and the trailing stage is
skipped when it is not part of the BDDL goal (e.g., ``move away''). This gate turns the open-loop prompt
schedule of a clock-driven harness into a closed-loop one and is the default for all generalist
evaluations.

\subsection{Specialists: full-parameter vs.\ LoRA SFT}\label{sec:spec}
Both specialist recipes start from the generalist and drop stage prompts in favour of a single
constant task prompt, so at inference no value model is needed. They differ in what is trained,
on which data, and for how long (Table~\ref{tab:recipes}).

\paragraph{Full-parameter SFT.} All 3.35B parameters are trained on one task's stage-annotated 10\,Hz
anchors (train+held-out), with prompt ``\texttt{Task ID: $k$, Task Name: <task>}'', learning rate
$2.5\times10^{-6}$ (cosine, 1k warm-up), batch 64 on 4 GPUs with FSDP. We ran 51 tasks in three rounds
(5 tasks for 5 epochs, then 10 and 36 tasks for 3 epochs) and evaluate the epoch-3 checkpoint
(7k--47k steps, 4--24 hours on 4 GPUs per task).

\paragraph{LoRA SFT and the EXPO-FT recipe.} EXPO-FT~\cite{dong2026expoft} starts RL from a task-specific
LoRA~\cite{hu2022lora} SFT of \piz{} in OpenPI: rank-16 adapters on the 2B Gemma LLM and rank-32
adapters on the 300M action expert, with the vision encoder and action projections left fully
trainable; it is trained on 10--40 demonstrations until it reaches roughly 40\% success, using
task-specific normalisation statistics, and then hands over to online RL. Our LoRA recipe keeps the
same LLM and action-expert ranks but differs in four ways. (1) \emph{Adapters on the vision encoder}:
SigLIP gets rank-32 LoRA instead of full training, and only the tensors LoRA cannot reach are unfrozen
(vision extras, \texttt{action\_in/out\_proj}, \texttt{time\_mlp\_in/out}). (2) \emph{Initialisation}
from our 100-task generalist (or the Comet checkpoint for five 2025 tasks) instead of a generic base.
(3) \emph{Much more data and compute}: 2 epochs over all $\sim$200 demonstrations of the task at the
native 30\,Hz (0.6--3.6M frames, 20k--111k updates at effective batch 64 via gradient accumulation,
lr $2.5\times10^{-5}$), with the inherited 2025 normalisation statistics. (4) \emph{No RL phase}:
best-of-$N$ chunk selection reappears only inside RSI, with a geometric score instead of a learned Q.
The prompt is the task name (or the full instruction for four tasks).

\begin{table}[t]
\centering\small
\caption{Specialist recipes compared with the SFT stage of EXPO-FT~\cite{dong2026expoft}.}
\label{tab:recipes}
\setlength{\tabcolsep}{3pt}
\begin{tabular}{llll}
\toprule
 & EXPO-FT SFT stage & Ours: LoRA SFT & Ours: full SFT \\
\midrule
Init & \piz{} base & our generalist (5 tasks: Comet) & our generalist \\
LLM / action expert & LoRA r16 / r32 & LoRA r16 / r32 & full / full \\
Vision encoder & fully trained & LoRA r32, extras unfrozen & full \\
Action proj., time MLP & trained & trained (\texttt{unfreeze\_extra}) & trained \\
Data per task & 10--40 real demos & $\sim$200 demos, 30\,Hz frames & $\sim$200 demos, 10\,Hz \\
Schedule & to $\approx$40\% SR & 2 ep., 20k--111k updates & 3 ep., 7k--47k updates \\
LR / batch & -- & $2.5\times10^{-5}$ / 64 & $2.5\times10^{-6}$ / 64 \\
Norm stats & task-specific & inherited (2025) & inherited (2025) \\
Prompt & task instruction & task name & ``Task ID, Task Name'' \\
After SFT & online RL, Q best-of-8 & none (RSI on some tasks) & none (RSI on some tasks) \\
\bottomrule
\end{tabular}
\end{table}

\subsection{Physical RSI with Claude Code}\label{sec:rsi}
For tasks where trained policies stall at a specific physical step, we let Claude Code improve the
\emph{system} around a frozen checkpoint. The agent works under fixed ground rules
(\texttt{STRATEGY.md}): at inference only RGB, depth and proprioception are available, and camera
extrinsics come from forward kinematics of the proprioceptive joints on the robot URDF; simulator
ground truth (object poses, predicates, Q-score) may be used offline for diagnosis and calibration,
never online. The release server is wrapped, not modified, and evaluation always uses the same 10
public instances.

\paragraph{Inputs.} (a) A \emph{replay buffer} recorded with \texttt{RECORD\_REPLAY=1}: per-step RGB-D for
all cameras, 61-D proprioception, executed actions and full chunks, the value trace, and the per-step
Q-score and predicate states. (b) \emph{User observations}: short natural-language notes from the
three team members running RSI, who watched failure videos in a replay viewer and told the agent
what they saw going wrong. (c) The task's BDDL goal and stage plan.

\paragraph{Loop.} The agent (1) diagnoses where and why each failed instance fails, with a scalar that
separates successes from failures; (2) picks an intervention from a small menu: a \emph{reach
precondition} (base servo to the pose distribution of successful episodes), a \emph{postcondition
veto} on the value gate (do not accept ``done'' unless proprioception or depth confirms, e.g.,
holding or lifted), \emph{re-approach} on a stalled stage, a scripted \emph{TAMP primitive} (IK to a
canonical pose calibrated on successes, then push/insert/attach along the measured surface normal),
\emph{probing} of a few hypotheses when a key feature is never seen, \emph{skip-last} for unscored
stages, and best-of-$N$ chunk selection with an FK score; (3) builds task-specific perception (colour
and shape masks lifted to 3D with depth, tracked in the gripper frame); (4) validates the code offline
by replaying recorded states through it; (5) runs a full 10-instance sweep and writes the per-instance
result back into the diagnosis. Each sweep is one ``version''; the agent keeps whichever is best.

\section{Results}\label{sec:results}
All numbers are on the 10 public instances per task (1{,}000 episodes per column) from our
evaluation board; ``success rate'' (\sr) is the fraction of successful episodes and Q is the mean
final Q-score. Per-source results come from the board (two generalist tasks were still running in the
snapshot; neither is affected below). The hybrid numbers are those of the submitted run: 304/1{,}000
successes (30.4\% \sr) and Q 0.481. It routes every task to its best board entry, plus two RSI policies
finished after the snapshot (tasks 37 and 89, included in the RSI results below); for three 0/10 tasks
the submitted rollouts come from the SFT checkpoint at $2\times$ rather than the slightly higher-Q
Pretrain one.

\begin{figure}[t]
\centering
\includegraphics[width=\textwidth]{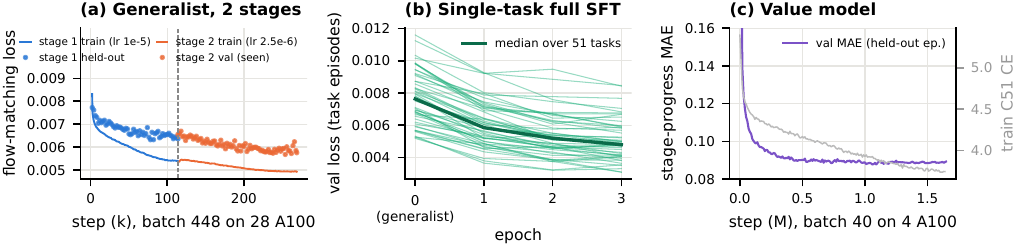}
\caption{Training dynamics. (a) Generalist flow-matching loss for both stages (stage-2 ``val'' is
seen data). (b) Held-out loss of the 51 full-parameter specialists per epoch; epoch 0 is the
generalist. (c) Value-model held-out MAE on stage progress and training cross-entropy.}
\label{fig:training}
\end{figure}

\subsection{Generalist: training, harness and results}
\paragraph{Training.} Stage 1 lowers the held-out loss from 0.0145 to 0.0064 and is still improving
slowly at 114k steps (Figure~\ref{fig:training}a); stage 2 lowers the loss a few percent further and
gives a small but consistent closed-loop gain (53 vs.\ 47 successes at $1\times$, 142 vs.\ 129 at
$2\times$). The value model reaches a held-out MAE of 0.089 on stage progress
(Figure~\ref{fig:training}c); its cross-entropy keeps falling while MAE flattens after $\sim$0.5M
steps.

\paragraph{Stride matters most.} At $1\times$ the generalist succeeds on 5\% of episodes but its
Q-score is already 0.20: it makes partial progress and then runs out of time. Doubling the stride
nearly triples success, to 12.9\% (Pretrain) and 14.2\% (SFT), and raises Q to 0.32
(Table~\ref{tab:families}). The gain is broad: 39 tasks improve and 8 get worse. The same holds
for every family, so all sources enter the router at both strides.

\paragraph{Value gate.} On a full diagnostic sweep of the stage-1 checkpoint, one third of the stages
ended by the backstop timeout rather than the value gate, and those stages used 48\% of simulator
time; a third of them were near-misses that peaked just below threshold. The gate is therefore
helpful but conservative, which partly explains why the faster stride pays off.

\begin{table}[t]
\centering\small
\caption{Results per policy source at $1\times$ and $2\times$ stride (successes out of 10 per task,
averaged over the tasks each source was evaluated on). The last column compares each specialist
with the best generalist result on the same tasks. The hybrid row is the submitted run.}
\label{tab:families}
\setlength{\tabcolsep}{4.5pt}
\begin{tabular}{lrcccccc}
\toprule
 & & \multicolumn{2}{c}{$1\times$ stride} & \multicolumn{2}{c}{$2\times$ stride} & \multicolumn{2}{c}{best of both} \\
\cmidrule(lr){3-4}\cmidrule(lr){5-6}\cmidrule(lr){7-8}
Source & tasks & \sr & Q & \sr & Q & \sr & generalist \sr \\
\midrule
Generalist, Pretrain (114k) & 100 & 4.7\% & 0.195 & 12.9\% & 0.319 & \multirow{2}{*}{17.9\%} & \multirow{2}{*}{--} \\
Generalist, SFT (155k) & 100 & 5.3\% & 0.199 & 14.2\% & 0.323 & & \\
Full-parameter SFT & 51 & 11.8\% & 0.265 & 22.4\% & 0.369 & 24.1\% & 18.4\% \\
LoRA SFT & 76 & 13.0\% & 0.285 & 18.5\% & 0.351 & 21.4\% & 19.7\% \\
Physical RSI & 15 & \multicolumn{4}{c}{54.0\%, Q 0.565 (task-specific harness)} & 54.0\% & 37.3\%$^\dagger$ \\
\midrule
\textbf{Hybrid (final submission)} & 100 & \multicolumn{4}{c}{best source per task} & \multicolumn{2}{c}{\textbf{30.4\%}, Q \textbf{0.481}} \\
\bottomrule
\multicolumn{8}{l}{\footnotesize $^\dagger$ best of all trained policies (generalist and specialists) on the 15 RSI tasks.}
\end{tabular}
\end{table}

\begin{figure}[t]
\centering
\includegraphics[width=\textwidth]{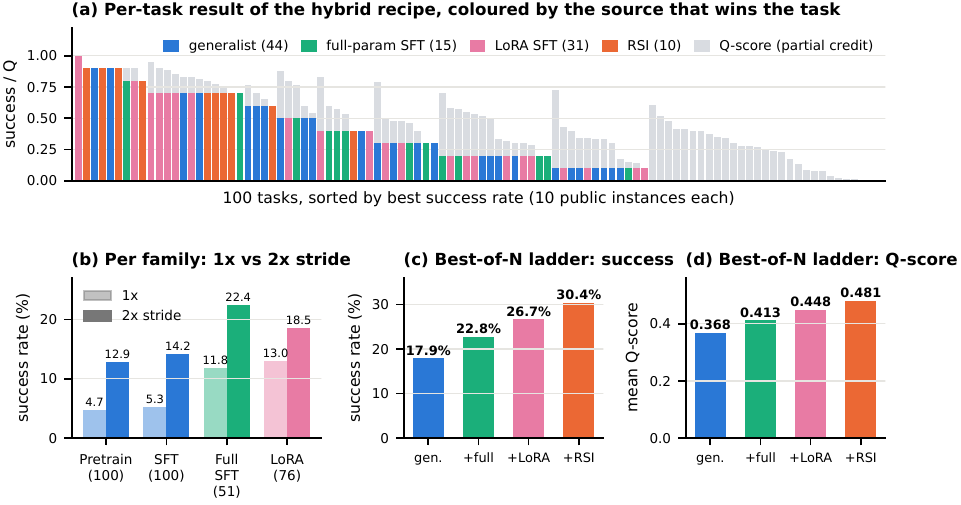}
\caption{Hybrid results. (a) Best success rate per task (coloured by the winning source) with its
Q-score behind it, from the submitted rollouts. (b) Every family gains from the $2\times$ stride.
(c, d) The best-of-$N$ ladder as sources are added to the router; the last rung is the submission.}
\label{fig:results}
\end{figure}

\subsection{Specialists: training dynamics and evaluation}
\paragraph{Full-parameter SFT.} All 51 runs finished. Starting from the generalist, the per-task
held-out loss drops by a median 34\% (range 17--45\%) after 3 epochs, from 0.0076 to 0.0048, with most
of the gain in the first epoch and no sign of over-fitting on held-out episodes
(Figure~\ref{fig:training}b). In closed loop the specialists reach 22.4\% at $2\times$ stride, against
18.4\% for the generalist's best on the same 51 tasks.

\paragraph{LoRA SFT.} LoRA training is $\sim$2$\times$ the samples of full SFT per task (2 epochs at
30\,Hz vs.\ 3 epochs at 10\,Hz) but updates a small fraction of the weights. On its 76 tasks it reaches
18.5\% at $2\times$ (21.4\% best of both strides) versus 19.7\% for the generalist. LoRA loss logs
were not archived, so we select checkpoints by closed-loop success (usually the end of epoch 2).

\begin{figure}[t]
\centering
\includegraphics[width=\textwidth]{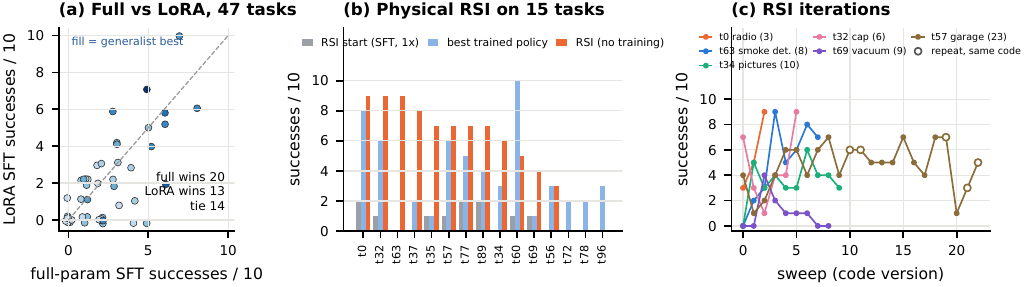}
\caption{(a) Full-parameter vs.\ LoRA SFT on 47 shared tasks (best stride; marker fill = generalist
best). (b) RSI on 15 tasks: the checkpoint RSI started from, the best trained policy of any family,
and RSI. (c) Full 10-instance sweep success per RSI code version for the six tasks with a complete local
history (number of sweeps in brackets). Hollow markers re-run unchanged code: the same
\emph{sweeping\_garage} configuration scored 7, 7, 3 and 5, so run-to-run variance is about $\pm2$.}
\label{fig:specialists}
\end{figure}

\paragraph{Full vs.\ LoRA.} On the 47 tasks with both specialists (Figure~\ref{fig:specialists}a),
full SFT is better on average (24.3\% vs.\ 19.6\% \sr, Q 0.400 vs.\ 0.343) and wins 20 tasks against
13 for LoRA, with 14 ties. The LoRA Q-score is even slightly below the generalist (0.358), but its
successes are complementary: LoRA wins 31 tasks in the final router, full SFT 15
(Figure~\ref{fig:results}a). The best LoRA result, 10/10 on \emph{scrubbing\_bathroom\_floor}, is the
only perfect task. Adding full SFT to the generalist raises the hybrid from 17.9\% to 22.8\% \sr, and
adding LoRA raises it to 26.7\% (Figure~\ref{fig:results}c,d).

\subsection{Physical RSI on 15 tasks}
We targeted 15 tasks, each with a complete 10-instance sweep (Table~\ref{tab:rsi},
Figure~\ref{fig:specialists}b). From a baseline of 11/150 successes for the stage-2 generalist at
$1\times$, RSI reaches 81/150 (54.0\%), against 56/150 for the best trained policy of any family on
the same tasks; it is the best source on 10 tasks and lifts the hybrid from 26.7\% to 30.4\%.

\begin{table}[t]
\centering\small
\caption{RSI per task (successes / 10). ``Start'' is the generalist SFT checkpoint at $1\times$ with
the value gate; ``trained'' is the best trained policy of any family; bold marks the 10 tasks where RSI
is the best source.}
\label{tab:rsi}
\footnotesize\setlength{\tabcolsep}{3.2pt}
\begin{tabular}{lccc@{\hskip 16pt}lccc}
\toprule
Task & start & trained & RSI & Task & start & trained & RSI \\
\midrule
0 turning\_on\_radio & 2 & 8 & \textbf{9} & 89 installing\_a\_fax\_mach. & 2 & 4 & \textbf{7}\\
32 wash\_a\_baseball\_cap & 1 & 6 & \textbf{9} & 34 hanging\_pictures & 0 & 3 & \textbf{6}\\
63 installing\_smoke\_det. & 0 & 0 & \textbf{9} & 69 vacuuming\_floors & 1 & 1 & \textbf{4}\\
37 clean\_a\_trumpet & 0 & 2 & \textbf{8} & 60 scrubbing\_bathroom\_floor & 1 & 10 & 5\\
35 camera\_to\_tripod & 1 & 1 & \textbf{7} & 56 make\_rose\_centerpieces & 0 & 3 & 3\\
57 sweeping\_garage & 1 & 6 & \textbf{7} & 72 cook\_a\_frozen\_pie & 0 & 2 & 0\\
77 installing\_a\_modem & 2 & 5 & \textbf{7} & 78 make\_cabinet\_doors & 0 & 2 & 0\\
 & & & & 96 cook\_broccolini & 0 & 3 & 0\\
\midrule
\multicolumn{8}{l}{Total over 15 tasks: start 11, best trained 56, RSI 81 successes out of 150.} \\
\bottomrule
\end{tabular}
\end{table}

\begin{figure}[t]
\centering
\includegraphics[width=\textwidth]{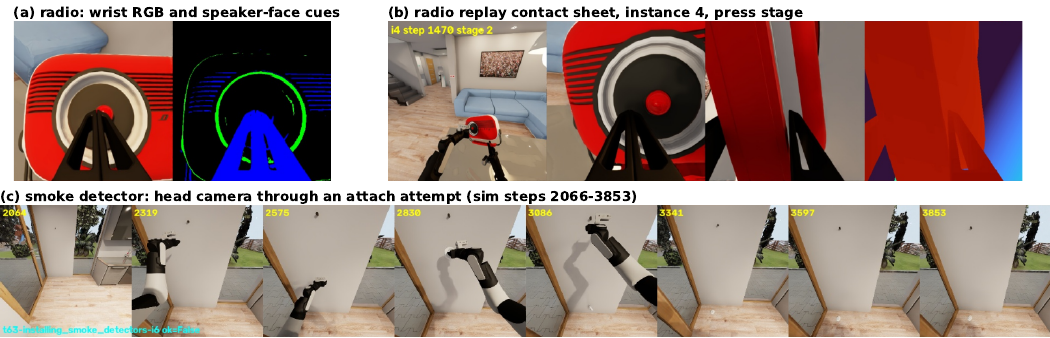}
\caption{Replay-buffer views used by the coding agent. (a) The speaker-face detector written for
\emph{turning\_on\_radio} combines the white ring and dark cone (mask overlay) with the red button and
is tracked in the gripper frame. (b) A contact sheet of all cameras around the press stage, the main
diagnostic artefact. (c) Head-camera frames of \emph{installing\_smoke\_detectors} during an attach
attempt; the nail is the small dark spot on the wall.}
\label{fig:qual}
\end{figure}

\paragraph{Replay buffer and user observations.} Every RSI decision starts from recorded failures
(Figure~\ref{fig:qual}). On
\emph{turning\_on\_radio} the replays showed two dominant failure modes: navigation ending with the
radio outside the reachable region, and the radio grasped with its speaker face turned away, so the
press missed. A reach precondition and a postcondition veto gave +2 successes; a perception module
that finds the speaker face (white ring, dark cone, red button) in the wrist camera, tracked in the
gripper frame, plus a scripted reorient-and-press gave +4 (3$\to$5$\to$9/10 over two versions). Human
observations mainly narrow the search: they tell the agent which stage and which physical symptom to
quantify first, after which the replay buffer supplies the numbers.

\paragraph{Claude Code TAMP.} On \emph{installing\_smoke\_detectors} no trained policy ever
succeeded. The agent first bought time by scripting the easy stages (base servo, scripted grasp,
$2\times$ stride in navigation), which made the attach stage reachable. It then wrote an
offline-only simulator wrapper logging the attach predicate's geometry, which revealed a 12$^\circ$ yaw
bias and a 3--4.5\,cm low nail point where perception reported $\le2^\circ$ error. Calibrated
constant offsets plus a search over fresh first contacts (``pecks''), instead of sliding while
pressed, brought the task from 0 to 9/10. Figure~\ref{fig:specialists}c shows the version history:
0$\to$2$\to$3$\to$9$\to$5$\to$6$\to$8$\to$7, i.e., identical attach code scored 9 and 5, so the
agent must re-run before crediting a change.

\paragraph{Auto-improve.} The loop is largely autonomous: each version is a code diff, an offline
replay check and a sweep (Figure~\ref{fig:specialists}c). Some tasks jump once the right step is
fixed (\emph{wash\_a\_baseball\_cap} 1--4$\to$9/10; \emph{vacuuming\_floors} 0$\to$4/10 by locking the
holding arm). Others show the limit: \emph{hanging\_pictures} oscillates between 3 and 6 over ten
sweeps and \emph{sweeping\_garage} between 1 and 7 over 23. When failures are spread over several
stages, each fix helps some instances and hurts others, and $n{=}10$ cannot separate them, so the
agent keeps the best version, not the last.

\subsection{Hybrid recipe and task routing}
The router chooses, per task, the source and stride with the most public-instance successes (ties
broken by Q-score). Every source contributes: of the 100 winning entries, 44 come from the generalist
(35 of them at $2\times$ stride), 15 from full-parameter specialists, 31 from LoRA specialists and 10
from RSI, and $2\times$ stride is chosen for 67 of the 90 trained-policy winners. The hybrid is equally
strong on the 2025 tasks (30.2\% \sr, Q 0.493) and on the 50 new 2026 tasks (30.6\%, Q 0.468), so the
generalist transfers to new tasks as well as it does to tasks seen in the Comet initialisation.

\paragraph{Why Q is much higher than success.} The hybrid's Q-score (0.481) is 1.6$\times$ its success
rate. BDDL goals are written over end states, so the credit is concentrated: ``move to'' and ``pick up
from'' make up 59\% of all plan stages yet set almost no goal literals, while ``place in/on'' stages
are 19\% of stages and 74\% of the scoring ones. For 26 tasks a single stage carries the entire
Q-score, so one failed grasp separates 1.0 from 0.0; on the other tasks partial credit accumulates
from the placements completed before the timeout. This is also why the $2\times$ stride helps so
much: more placements fit in the time budget, turning partial credit into completed goals.

\section{Limitations}\label{sec:lim}
\paragraph{The value model sees no negatives.} The value model is trained only on successful
demonstrations with elapsed-time labels, so it measures ``how far into a typical successful stage
this looks'' rather than whether the stage is going to succeed. It cannot recognise a failed grasp
that looks like a late grasp, which is exactly what RSI's postcondition vetoes patch by hand. Training
on failed rollouts from our own replay buffers, with Q-score or predicate changes as labels, would
turn it into a real success critic, as in RECAP~\cite{pi2025recap}.

\paragraph{No RL.} We did no reinforcement learning. A single episode takes minutes of wall-clock time
in OmniGibson, and our simulator budget went into the more than 6{,}000 evaluation episodes behind
the router plus the RSI sweeps. EXPO-FT-style edit policies~\cite{dong2026expoft} or RLT~\cite{xu2026rlt} need thousands of
on-policy chunks per task; a faster simulator mode or a learned latent world
model~\cite{assran2025vjepa2,hafner2023dreamerv3} trained on the 1{,}953 hours of demonstrations plus
our replays would make this feasible.

\paragraph{RSI coverage and closing the loop.} RSI is applied to 15 of 100 tasks, and each task takes
several agent-hours of iteration and sweeps. Its improvements live in task-specific code rather than in
the policy, and n=10 sweeps make credit assignment noisy. The natural next step is to treat RSI
rollouts as data: successful scripted episodes become demonstrations, and the replays become
negatives for the value model, so a retrained VLA absorbs what the agent discovered.

\section{Conclusion}
We went from a \piz{} generalist on 100 tasks, driven by a stage-progress value model, to per-task
full-parameter and LoRA specialists, and added a coding agent in the loop that improves the robot
system without training. A per-task router over these sources gives \textbf{30.4\% success} with a
high mean Q-score of 0.481, 8th on the final leaderboard and statistically close to ranks 4--7
(Appendix~\ref{app:ranking}). Three lessons stand out: action stride is
the cheapest large gain under tight timeouts; full-parameter and LoRA specialists are complementary
rather than interchangeable; and a coding agent with replay buffers and offline ground truth can turn
a 0/10 task into 9/10 in a handful of iterations, a form of physical recursive self-improvement that
we expect to feed back into VLA training.

\section*{AI Use Statement}
AI-assisted tools were used for language polishing and software development. The authors reviewed
and verified all AI-assisted content and take full responsibility for this work.

\clearpage
\normalsize
\appendix
\section{Final challenge ranking}\label{app:ranking}
Table~\ref{tab:ranking} lists the top of the final 2026 leaderboard~\cite{b1k2026leaderboard}, which
ranks by Q-score. Entries whose scores were verified by the organisers are listed first, followed by
entries with self-reported scores. Of the 57 ranked entries, our submission (VLA+RSI, team \emph{Tasman3001}) ranks
\textbf{8th} with the self-reported public-instance result of Section~\ref{sec:results}:
304/1{,}000 successes (30.4\%) and Q 0.481.

\begin{table}[h]
\centering\footnotesize
\caption{Top 20 of the \textbf{57 ranked entries} on the final BEHAVIOR-1K 2026 leaderboard (6 with
verified and 51 with self-reported scores), as published on Nov.~1, 2026. Ranks 1--6 (above the rule)
have scores verified by the organisers and ranks 7--20 self-reported scores; each group is ranked by
Q-score. Names, affiliations and methods as listed on the leaderboard.}
\label{tab:ranking}
\setlength{\tabcolsep}{3pt}
\begin{tabular}{rl>{\raggedright\arraybackslash}p{3.3cm}lcc}
\toprule
Rank & Team & Affiliation & Method & Q-score & \sr{} (\%) \\
\midrule
1 & The North Star & Huawei Noah EAI Team & Hierarchical Physical RSI & 0.683 & 48.2 \\
2 & IF1001 & Intellifusion & VLA WAM & 0.615 & 41.2 \\
3 & Cyber & Xiaomi Robotics & WAM & 0.596 & 39.6 \\
4 & Anyverse & Anyverse-Autolab & A$^2$MEAS & 0.498 & 32.0 \\
5 & Autolab & Anyverse-Autolab & A$^2$WLA & 0.495 & 30.9 \\
6 & XYRobot & Beijing XY Robot Technology Co., Ltd. & VLA+RSI & 0.484 & 28.9 \\
\midrule
7 & asteroid & CLab & Agent + WAM & 0.514 & 30.8 \\
\textbf{8} & \textbf{Tasman3001 (ours)} & \textbf{Ambarella, Inc.} & \textbf{VLA+RSI} & \textbf{0.481} & \textbf{30.4} \\
9 & Robot Learning Collective & Independent & Modified PI0.5 and Astra & 0.446 & 27.3 \\
10 & VGI-SKT & SNU / SKT & VLA & 0.445 & 22.3 \\
11 & Anyverse-A2R & Anyverse-A2R & A2R & 0.432 & 24.7 \\
12 & multi & mor & Multi VLA & 0.430 & 19.8 \\
13 & SORA & Independent & only one VLA model & 0.420 & 22.5 \\
14 & MXI & Beijing 1011 Technology Co., Ltd. & VLA + GPT & 0.419 & 22.7 \\
15 & The Southern Cross & Independent & VLA & 0.410 & 23.0 \\
16 & Lion & Lionrock AI lab & Lion-vla & 0.408 & 21.8 \\
17 & Huawei AI Algorithm Dept & Huawei Technologies Co., Ltd. & GPT6 code-as-policy & 0.408 & 25.2 \\
18 & newbie & morphic \& 4dvlab & pi05 & 0.404 & 21.7 \\
19 & VERA & AXXX & VERA-Volve & 0.400 & 25.0 \\
20 & Mirua & Xiaomi Robotics & XR1 & 0.397 & 19.8 \\
\bottomrule
\end{tabular}
\end{table}

\paragraph{Ranks 4--8 are statistically close.} The entries ranked 4th to 7th are within 0.004--0.034
Q-score and 1.7 points of success rate of ours. Sampling noise alone is of this size. Over
our 1{,}000 episodes the standard error is 1.45 points of success rate (95\% interval 27.5--33.3\%) and
0.013 Q-score (95\% interval 0.455--0.506). Assuming each of these entries was also scored on about
1{,}000 episodes with a similar spread, every pairwise difference to ours has $|z| < 1.9$ (largest:
rank 7 in Q-score, $z \approx 1.8$; all success-rate differences have $|z| < 0.9$), so none is
significant at the 5\% level. The true closed-loop variance is larger still, because the BEHAVIOR-1K
simulator is not deterministic across runs: physics, contacts and timing vary from run to run, and
small differences compound over episodes of several minutes.
Scores computed from different evaluation runs, as on this
leaderboard, therefore cannot reliably order entries this close.

\paragraph{Resource limits and scope.} The solution was built under a fixed budget of GPU hours and
coding-agent tokens, which shaped what we explored:
\begin{itemize}
\item \emph{GPU hours.} The two generalist stages alone took about 7.9k A100-hours (28 GPUs for
128.5\,h and $\approx$155\,h), the value model another 430 A100-hours, each of the 51 full-parameter specialists 4--24\,h on 4 GPUs,
and the 76 LoRA specialists 20k--111k updates each (Tables~\ref{tab:config} and~\ref{tab:recipes}).
Closed-loop evaluation is slow as well: each episode takes minutes of simulator time, and the
router is built on more than 6{,}000 evaluation episodes. No budget was left for reinforcement learning.
\item \emph{One model family.} We only explored VLA policies (\piz{} and its specialists). We did not
train world-action models (\S\ref{sec:related}), which appear in the method names of three of the seven
entries above ours.
\item \emph{RSI on 15 tasks only.} Each RSI task takes several agent-hours of diagnosis, coding and
10-instance sweeps, and the coding-agent token budget limited us to 15 of the 100 tasks.
\end{itemize}

\paragraph{Room for improvement.} The parts of the solution that scale with budget are far from
saturated. RSI raised its 15 tasks from 11 to 81 successes out of 150 without any training; in the
submission these tasks reach 62.0\% success (Q 0.664), against 24.8\% (Q 0.448) for the other 85
tasks, which still run trained policies only. Not every task benefits (three RSI tasks stayed at
0/10), but extending RSI to more of the remaining tasks is the most direct route to a higher score.
Section~\ref{sec:lim} lists the limitations and our planned next steps: (i) train the value model on
failed rollouts from our replay buffers so that it becomes a real success critic; (ii) add RL, which
needs a faster simulator mode or a learned latent world model; and (iii) apply RSI to more tasks and
close the loop by retraining the VLA on successful RSI episodes, with RSI failures as negatives for the
value model.

\clearpage
\section{Value model: architecture, stage frames and value curves}\label{app:vm}
This appendix expands \S\ref{sec:vm}. The value model answers one question for the stage-conditioned
policy: \emph{how far through the current skill is the episode?} Its output drives the stage prompt
of the generalist (and of the RSI wrappers built around it) at inference.

\subsection{Architecture and training}
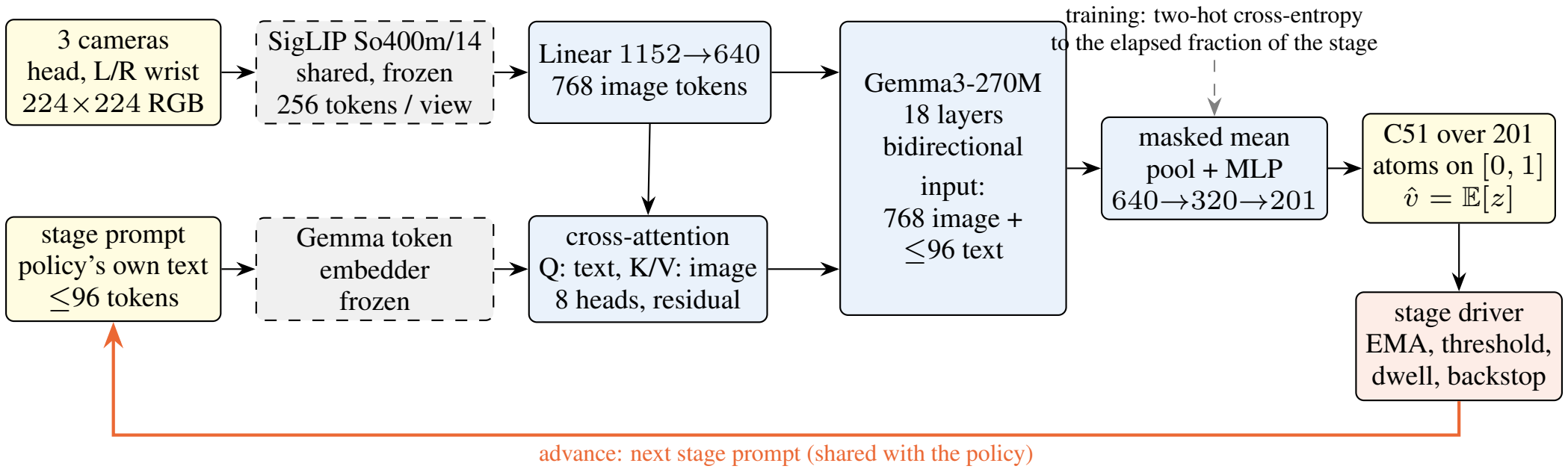
\begin{figure}[h]
\centering
\begin{tikzpicture}[font=\scriptsize, >=Stealth, node distance=3mm,
  blk/.style={draw, rounded corners=2pt, align=center, inner sep=2.5pt, minimum height=9mm},
  frz/.style={blk, fill=gray!12, dashed},
  trn/.style={blk, fill=cgen!10},
  io/.style={blk, fill=yellow!14},
  lab/.style={font=\tiny, inner sep=1pt, align=center}]
\node[io, minimum width=19mm] (cams) {3 cameras\\head, L/R wrist\\$224{\times}224$ RGB};
\node[frz, right=of cams, minimum width=21mm] (sig) {SigLIP So400m/14\\shared, frozen\\256 tokens / view};
\node[trn, right=of sig, minimum width=19mm] (proj) {Linear $1152{\to}640$\\768 image tokens};
\node[io, below=8mm of cams, minimum width=19mm] (prompt) {stage prompt\\policy's own text\\$\le$96 tokens};
\node[frz, right=of prompt, minimum width=21mm] (emb) {Gemma token\\embedder\\frozen};
\node[trn, right=of emb, minimum width=19mm] (xattn) {cross-attention\\Q: text, K/V: image\\8 heads, residual};
\node[trn, right=6mm of proj, yshift=-8.5mm, minimum width=20mm, minimum height=26mm] (gemma)
  {Gemma3-270M\\18 layers\\bidirectional\\[2pt]input:\\768 image +\\$\le$96 text};
\node[trn, right=of gemma, minimum width=15mm] (head) {masked mean\\pool + MLP\\$640{\to}320{\to}201$};
\node[io, right=of head, minimum width=16mm] (out) {C51 over 201\\atoms on $[0,1]$\\$\hat v=\mathbb{E}[z]$};
\node[blk, fill=crsi!12, below=6mm of out, minimum width=16mm] (gate) {stage driver\\EMA, threshold,\\dwell, backstop};
\node[lab, above=5mm of head] (loss) {training: two-hot cross-entropy\\to the elapsed fraction of the stage};
\draw[->] (cams) -- (sig);
\draw[->] (sig) -- (proj);
\draw[->] (prompt) -- (emb);
\draw[->] (emb) -- (xattn);
\draw[->] (proj.south) -- (xattn.north);
\draw[->] (proj.east) -- (gemma.west |- proj.east);
\draw[->] (xattn.east) -- (gemma.west |- xattn.east);
\draw[->] (gemma) -- (head);
\draw[->] (head) -- (out);
\draw[->] (out) -- (gate);
\draw[->, dashed, gray] (loss) -- (head);
\draw[->, crsi, thick] (gate.south) -- ++(0,-3mm) -| node[lab, pos=0.25, below=1pt, text=crsi] {advance: next stage prompt (shared with the policy)} (prompt.south);
\end{tikzpicture}
\caption{Value-model architecture (683M parameters, 270M trained). Dashed boxes are frozen. The output
progress $\hat v$ drives the stage driver of \S\ref{sec:vm}, which advances the stage prompt shared by
the policy and the value model.}
\label{fig:vm_arch}
\end{figure}

Figure~\ref{fig:vm_arch} shows the model. Each of the three camera views (head, left wrist, right
wrist; $224{\times}224$ RGB) is encoded by a shared, frozen SigLIP-So400m/14
tower~\cite{zhai2023siglip} into 256 patch tokens, which a linear layer projects from 1152 to the
640-dimensional width of Gemma3-270M~\cite{team2025gemma3}: 768 image tokens in total. The prompt is
the policy's own stage prompt, character for character
(``\texttt{Task ID: 0, Skill Stage ID: 1, Skill Name: pick up from radio, coffee table}''); it is
embedded with Gemma's frozen token embedder ($\le$96 tokens; over all 404{,}796 (episode, stage)
prompts in the corpus the length is 19--65 tokens, median 24). The text tokens first attend to the
image tokens through one 8-head cross-attention layer with a residual connection, so that the skill
name picks out the relevant visual evidence. The 768 image tokens and the fused text tokens are then
concatenated and run through all 18 Gemma layers with bidirectional attention. A masked mean pool over
the 864 tokens feeds a two-layer MLP head (LayerNorm, $640{\to}320$, GELU, $320{\to}201$) whose
logits define a C51 distribution~\cite{bellemare2017c51} over 201 atoms evenly spaced on $[0,1]$; the
predicted progress is its expectation.

The model has 683.2M parameters: 413.2M in the frozen SigLIP tower, 268.1M in Gemma and 1.9M in the
projection, cross-attention and head; 270.0M are trained. The label of a frame is the elapsed fraction
of its annotated stage, $(t - t_\text{start})/(t_\text{end} - t_\text{start} - 1)$ clipped to
$[0,1]$, encoded as a two-hot target on the atoms and trained with cross-entropy. Training uses all
100 tasks: 65.9M frames from 18{,}774 demonstrations at 10\,Hz, with 1{,}226 whole episodes held out
for validation, for one epoch (1.648M steps at batch 40, AdamW, cosine schedule
$2.5{\times}10^{-5}\!\to\!2.5{\times}10^{-6}$, EMA 0.99, 4 A100 for 4.5 days). The held-out MAE falls
to 0.089 (Figure~\ref{fig:training}c), with most of the fit in the first 100k steps. Validation
cross-entropy bottoms out at 470k steps and then rises while the MAE keeps improving: the predicted
distribution becomes less sharp while its mean stays accurate. The gate consumes only the mean, so
we ship the final step. A distributional head is used because progress is often ambiguous from a
single frame (a robot pausing mid-reach could be 30\% or 60\% through), which a 201-atom distribution
can represent and an L2 regressor can only average.

\subsection{Sample multi-stage episodes}
\begin{figure}[h]
\centering
\includegraphics[width=\textwidth]{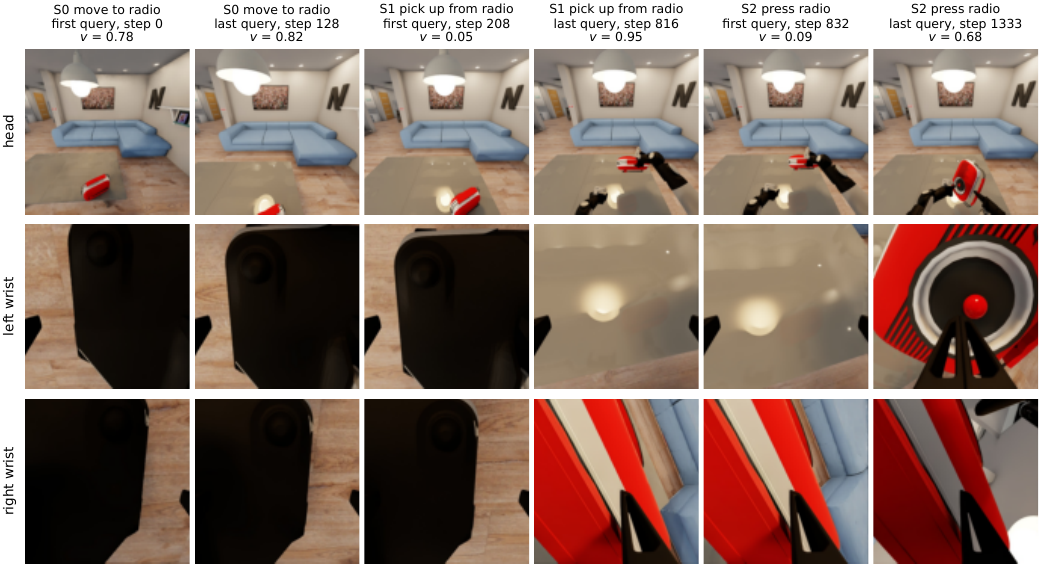}\\[1pt]
{\small (a) \emph{turning\_on\_radio}, instance 304: all three cameras at the first and last value
query of each stage, with the raw predicted progress $v$.}\\[5pt]
\includegraphics[width=\textwidth]{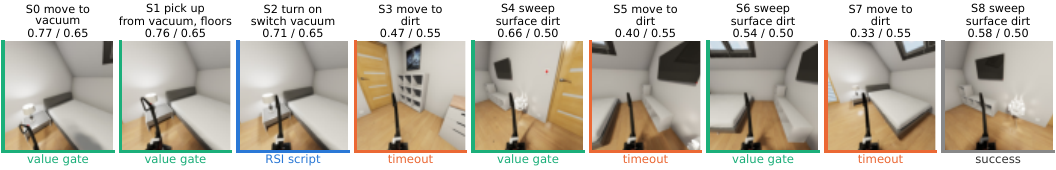}\\[1pt]
{\small (b) \emph{vacuuming\_floors}, instance 301: head camera at the last value query of each of its
nine stages, with EMA / threshold; the frame colour shows how the stage ended.}
\caption{Multi-stage rollouts seen through the value model's inputs. S2 of (a) and S2 of (b) are
executed by RSI scripts (the scripted press and the switch toggle), the other stages by the policy.}
\label{fig:vm_frames}
\end{figure}

Figure~\ref{fig:vm_frames} shows what the model sees in two successful rollouts. The episodes come
from the replay buffers of our RSI release runs: the generalist SFT policy with this value model and
the gate settings of \S\ref{sec:vm}, around which the RSI wrapper takes control during some stages.
They are the only rollouts for which we kept the full per-query value trace together with the camera
frames. In \emph{turning\_on\_radio} (a) the visual evidence of progress is clear on every camera:
the radio grows in the head view as the robot approaches (S0), the wrist cameras fill with the radio
as it is grasped and lifted (S1), and the speaker face with the red button comes into the left wrist
view before the press (S2). The predicted progress follows: it drops to 0.05 at the start of S1,
when the prompt changes, and reaches 0.95 at the end of the grasp. \emph{vacuuming\_floors} (b) has
nine stages and is harder to read: once the vacuum is held, the frames of ``move to dirt'' and
``sweep surface'' look alike, and the value at the end of these stages stays near the threshold.

\subsection{How the value curves change through the stages}
\begin{figure}[h]
\centering
\includegraphics[width=\textwidth]{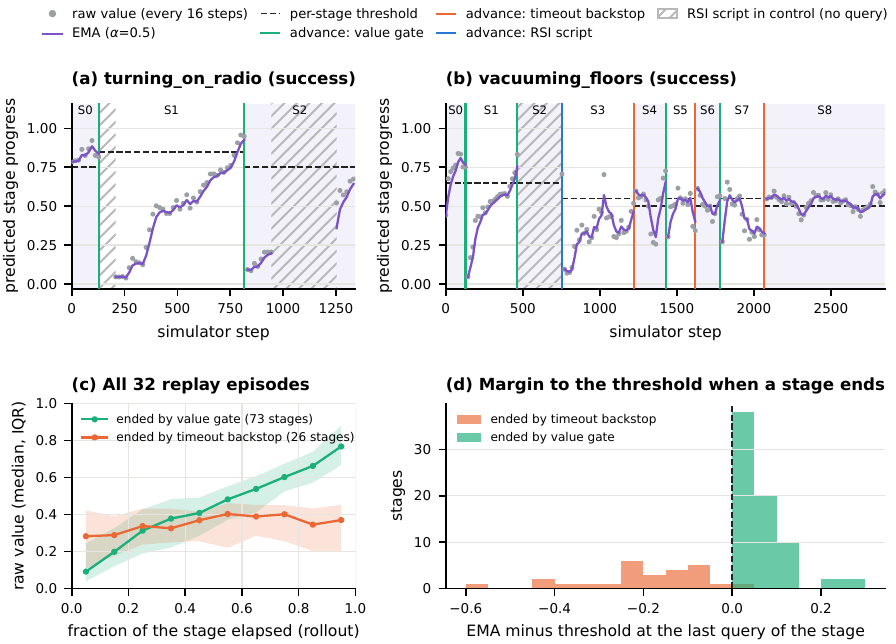}
\caption{Value curves through the stages. (a, b) Raw prediction every 16 steps, its EMA and the
per-stage threshold for the two episodes of Figure~\ref{fig:vm_frames}; vertical lines mark stage
advances and their cause. (c) Raw value against the fraction of the stage elapsed, over all 32 replay
episodes (\emph{turning\_on\_radio}, \emph{hanging\_pictures}, \emph{installing\_smoke\_detectors},
\emph{vacuuming\_floors}), for stages ended by the value gate and by the timeout backstop. (d) EMA minus
threshold at the last query of each stage.}
\label{fig:vm_curves}
\end{figure}

Figure~\ref{fig:vm_curves} plots the value traces of the two episodes and aggregates all 32 episodes
with recorded traces (four tasks, 111 stage endings).
\begin{itemize}
\item \emph{A sawtooth over the episode.} Within a stage the prediction rises roughly linearly; when the
prompt advances it falls back near zero and climbs again (radio S1: 0.05$\to$0.95 over 600 steps).
The EMA ($\alpha{=}0.5$) smooths the query-to-query jitter of the raw prediction. Hatched spans are periods in which an RSI script controls the robot
and the value model is not queried (e.g., the reach servo of radio S1 and the scripted press of S2).
\item \emph{Gate vs.\ backstop.} Stages that the gate ends (73 of 111) show the intended shape: the
median raw value rises from 0.1 to 0.77 across the stage (Figure~\ref{fig:vm_curves}c). Stages that
the timeout backstop ends (26) stay flat at 0.3--0.4 for their whole duration: the model does not
recognise progress there, either because the policy is not making any (a failed grasp, a robot stuck
against furniture) or because progress is not visible in the frames, as in the navigation and sweeping
stages of \emph{vacuuming\_floors} (b, S3, S5, S7). The remaining 12 endings are RSI scripts.
\item \emph{Near-misses.} At the end of a timed-out stage the EMA is a median 0.19 below its
threshold, but 7 of the 26 end within 0.1 of it (Figure~\ref{fig:vm_curves}d), consistent with the
diagnostic sweep in \S\ref{sec:gen}: the gate is conservative rather than wrong, and part of the
backstop time is spent on stages that were essentially complete.
\item \emph{Long stages flatten.} The final sweep of \emph{vacuuming\_floors} (S8, about 800 steps)
hovers around 0.5 for its entire length. The label is elapsed time, and how much dust is left is hard
to see in a single frame, so the model predicts the average. This is the limitation discussed in
\S\ref{sec:lim}: trained only on successful demonstrations with elapsed-time labels, the model
measures how far into a typical stage the frames look, not whether the stage is succeeding.
\end{itemize}

\clearpage
\section{Physical RSI: process, replay buffer and a worked case}\label{app:rsi}
This appendix expands \S\ref{sec:rsi} with the tooling behind the loop, the full history of one task,
\emph{hanging\_pictures}, and a rendering defect that the loop exposed.

\subsection{The loop}
Every RSI task starts from the trained generalist with the value gate (\S\ref{sec:vm}) and never trains
a network. One round is: (1) diagnose the recorded failures of the previous sweep; (2) state one
hypothesis and the metric that would confirm it (e.g., ``the held poster is more than 15$^\circ$ from
upright when it reaches the nail''); (3) change one thing in the wrapper code; (4) check the change
offline on recorded states; (5) run a full 10-instance sweep and write the per-instance outcome back
into the task's notes. The agent keeps the best version, not the last, and re-runs before crediting a
change, since unchanged code can move by $\pm2$ successes (Figure~\ref{fig:specialists}c). At inference
the wrappers see only what the policy sees, RGB, depth and proprioception, with camera poses from
forward kinematics. Simulator ground truth (object poses, attachment frames, predicate states) is
written by an offline diagnostics wrapper on the simulator side and is used only to diagnose and to
calibrate, never as an input at inference.

\subsection{Replay buffer and viewer}
\begin{figure}[h]
\centering
\includegraphics[width=\textwidth]{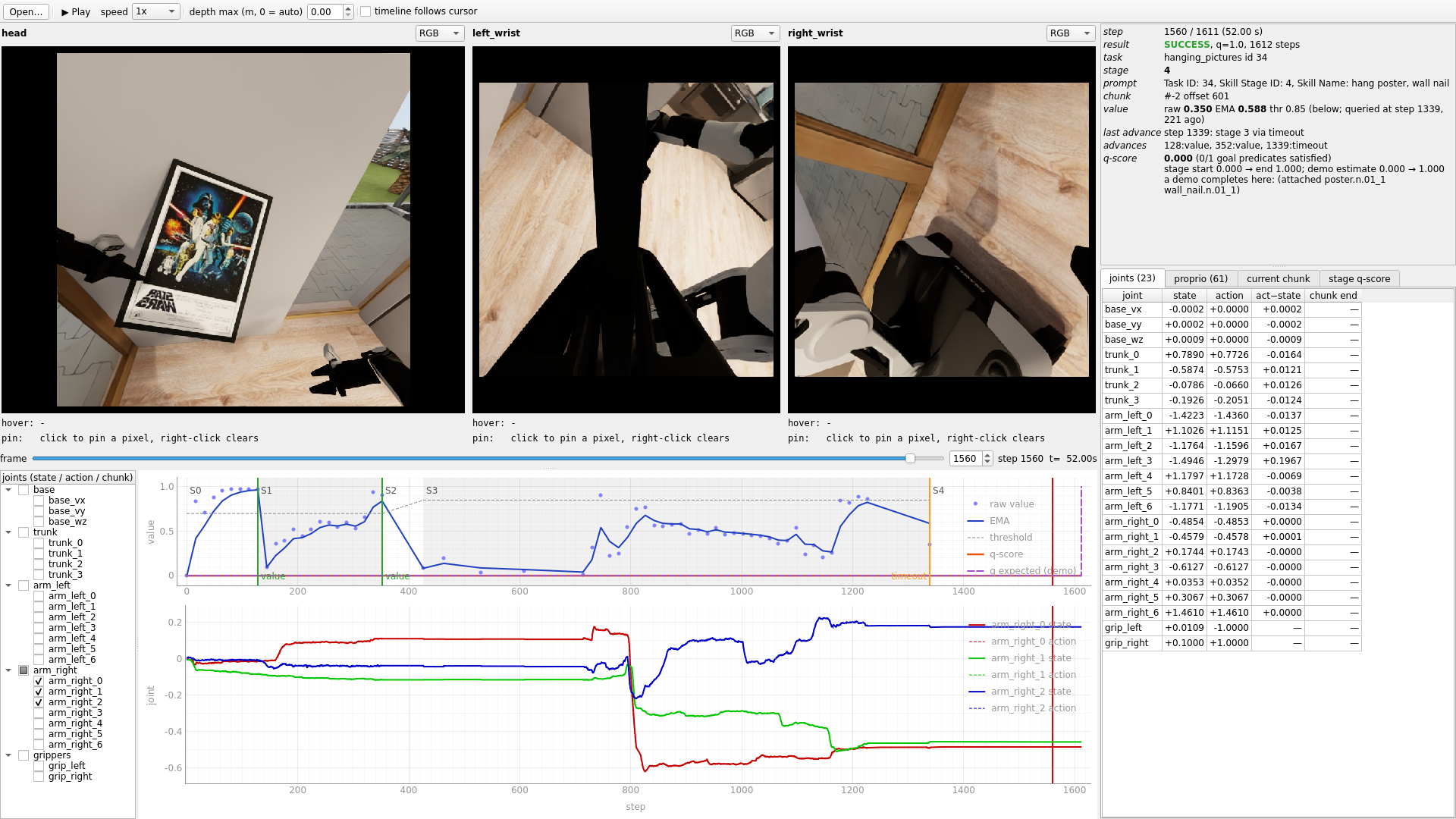}
\caption{The replay viewer on the release run of \emph{hanging\_pictures}, instance 301, at step 1{,}560
during the hang stage (screenshot rendered from the recorded buffer). Top: head and wrist cameras
(each switchable to depth, with a per-pixel readout). Middle: frame slider. Bottom: value-model raw
value, EMA and per-stage threshold with the stage advances (green: value gate, orange: timeout), the
Q-score, and the state and action of the ticked joints. Right: episode summary (result, stage, prompt,
value, advances, Q-score attribution) and tables of all 23 policy joints and 61 proprioception values.}
\label{fig:viewer}
\end{figure}

Each evaluation episode can record a replay buffer next to its result: for every simulator step the
three camera images (RGB as JPEG, depth as 16-bit PNG in millimetres), the 61-D proprioception, the
executed 23-D action and the predicted 32-step chunk, the stage index and every value query (raw value,
EMA, threshold), and, when enabled, the simulator's Q-score. Steps are stored in segments of 64
(about 0.4\,MB per step), with a per-episode stage table that lists the plan and the prompt of each stage, assigns each goal
predicate to the stage expected to satisfy it, and records the Q-score at the start and end of every
stage visit. The coding agent reads these buffers with short
scripts (timelines, contact sheets of all cameras around an event, per-stage statistics); a person
reads them with the desktop viewer of Figure~\ref{fig:viewer}, which shows the three cameras in RGB or
depth with a per-pixel readout of colour, depth and camera-frame 3D point, the value trace with every
stage advance and its cause, the state, action and chunk of any joint, and the Q-score against the
demonstration estimate. The person's observations from the viewer are the ``user observations'' of
\S\ref{sec:rsi}: short notes that tell the agent which stage and which physical symptom to quantify
first.

\subsection{Worked case: \emph{hanging\_pictures}}
\paragraph{Round 0: what fails.} The goal is a single predicate, the poster \emph{attached} to the wall
nail; the plan is move to poster, pick up, hand over, move to wall nail, hang (3{,}582-step budget).
The generalist with the value gate scored 0/10, every episode timing out. The replays and a timeline
script located two weak stages. The pick: in 3 of 10 episodes the robot never held the poster (it
pushed the upright poster over, or hovered over one lying flat), and in 2 more the pick and hand-over
used most of the budget. The hang: none of the 5 episodes that reached the wall with the poster in hand
attached it. Reading the attachment rule in the simulator source, and probing it offline, showed why:
on contact with the nail the poster attaches only if its attachment frame (top centre, 20.1\,cm above
its centre) is within 5\,cm and 15$^\circ$ of the nail's frame. Head RGB-D measurements during the hang
stage put the held poster 16--57$^\circ$ from upright and its hook 14--34\,cm below the nail and
11--34\,cm out from the wall: the policy pressed the poster flat on the wall below the nail and finally
let go.

\paragraph{Interventions.} The release (v18) adds, around the unchanged policy: a hybrid pick (the
policy picks first; from step 700 a scripted side-edge pinch with per-hand grasp templates taken from
successful policy grasps, a Cartesian lift and a gripper check), skipping the hand-over once a hand
holds the poster, a nail search with the head pitched up and a base servo to 0.92\,m from the nail, a
\emph{present} motion that shows the held poster to the head camera from several yaws until two views
agree on its pose in the gripper frame, a reachable base placement found by grid search on inverse
kinematics, and a hang primitive that pushes 4.5\,cm past the nail with the poster top leaning
6$^\circ$ into the wall, followed by a ``peck'' search of fresh first contacts ($\pm$8--12$^\circ$,
$\pm$1.5\,cm) that never releases the poster. Perception uses only RGB-D: the poster is the hole inside
its black frame plus a depth plane fit; the nail is a dark spot ringed by wall in a 1.67--1.75\,m height
window, with the wall normal from RANSAC.

\begin{figure}[h]
\centering
\includegraphics[width=\textwidth]{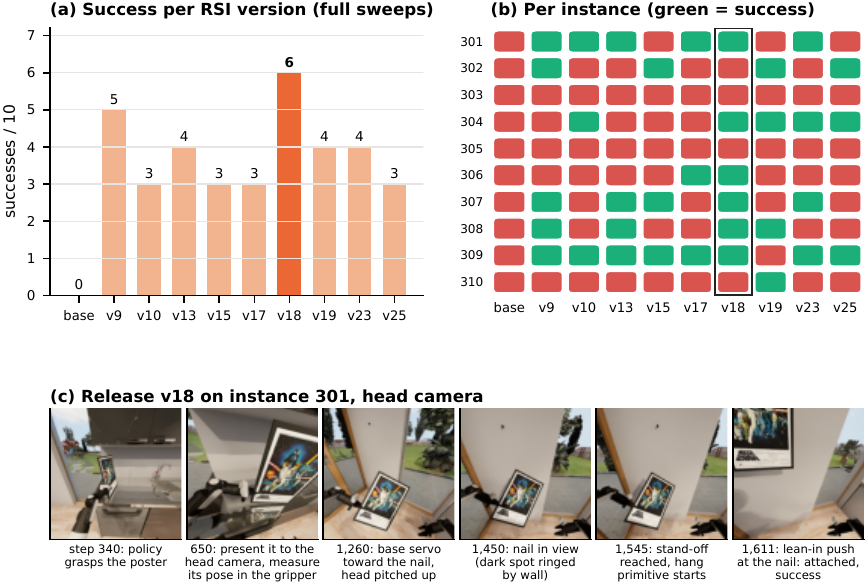}
\caption{\emph{hanging\_pictures} under RSI. (a) Successes per version over the ten full 10-instance
sweeps (base = generalist with the value gate). (b) Outcome per public instance; the box marks the
release v18. (c) The release on instance 301: the policy grasps the poster, the RSI wrapper presents it
to the head camera to measure the grasp, servos to the nail, places the base and hangs the poster with a
lean-in push (attached at step 1{,}612).}
\label{fig:rsi_t34}
\end{figure}

\paragraph{History.} Figure~\ref{fig:rsi_t34} shows the ten full sweeps among 25 versions (the others
were stopped early once their failure was clear, or superseded before running). The first working version (v9: hybrid pick, present,
peck search) jumped to 5/10; later versions added re-presenting and stowing (v10, 3/10), a look-up torso
and flat-poster pick (v13, 4/10), two-view confirmation (v15, 3/10), the 6$^\circ$ lean-in (v17, 3/10),
then a narrower nail height window, $\pm$30/60$^\circ$ present yaws and agreement with the grasp prior
(v18, 6/10, the release). Later attempts, with art-based top/bottom disambiguation (v19), a far
stand-off and carry pose (v23) or a longer nail range and head-up search (v25), fixed individual
instances but lost others (4, 4 and 3/10). In every success the poster attached at a first contact of a
push. Two instances never succeed: in 303 the poster lies flat on the counter and is never picked, and
in 305 it stands in a corner and is usually knocked flat. Since the same hang code scored 6/10 in v18 and
4/10 in v19 and v23, most of the spread between versions is run-to-run variance in the policy's pick and
navigation rather than in the scripted hang.

\subsection{A rendering defect: dust is visible in RGB but not in depth}
\begin{figure}[h]
\centering
\includegraphics[width=\textwidth]{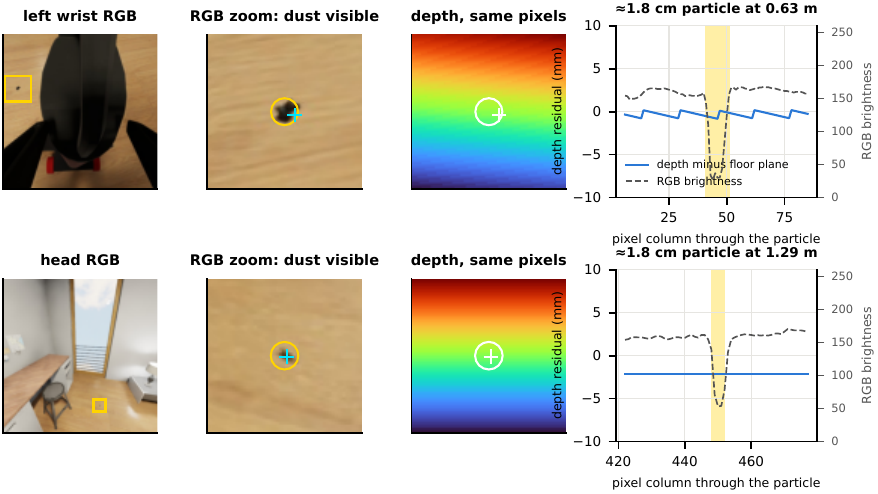}
\caption{Dust rendering defect in \emph{vacuuming\_floors}. Rows: left wrist camera (instance 301, step
1{,}300) and head camera (instance 302, step 0). From left: RGB with the zoom window; RGB zoom with the
dust particle (circle) and the offline projection of the simulator's ground-truth particle position
(+); depth over the same pixels (colour = range); a pixel row through the particle with the depth
residual to the fitted floor plane (blue, mm; the sawtooth is the 1\,mm depth quantisation) and the RGB
brightness (dashed). The particle darkens the RGB by 80--100 grey levels but leaves the depth flat.}
\label{fig:depth_defect}
\end{figure}

The RSI work on \emph{vacuuming\_floors} exposed a rendering defect: the dust cannot be seen in the
depth images. The task's dust is a set of 6--8 visual particles on the floor. Figure~\ref{fig:depth_defect}
shows two of them: a particle about 1.8\,cm across is a sharp dark blob in the RGB image of the left
wrist camera (0.63\,m away) and of the head camera (1.29\,m away), and the simulator's ground-truth
particle positions, projected offline into the same cameras, land on the blobs (within 6 and 1 pixels).
At the same pixels the depth image shows only the floor: after fitting a plane to the surrounding floor,
the depth at the particle deviates by $-0.3$\,mm (wrist; floor noise $\pm$0.4\,mm) and $-1.7$\,mm
(head; floor noise $\pm$1.6\,mm), i.e., nothing beyond the 1\,mm quantisation of the depth images. The
particles are therefore either not rendered into the depth pass or rendered as flat decals; either way,
depth-based perception cannot find them, and a detector has to rely on RGB alone (our RSI detector looks for small
dark blobs on the floor plane and has false positives). This matters for any RGB-D policy or perception
module on particle tasks; the policies in this report use RGB only, so it affects only the RSI
perception. We observed it on \emph{vacuuming\_floors}; we have not checked other particle systems.

\clearpage
\section{Rollouts on the new 2026 tasks}\label{app:2026}
\begin{figure}[p]
\centering
\includegraphics[width=\textwidth]{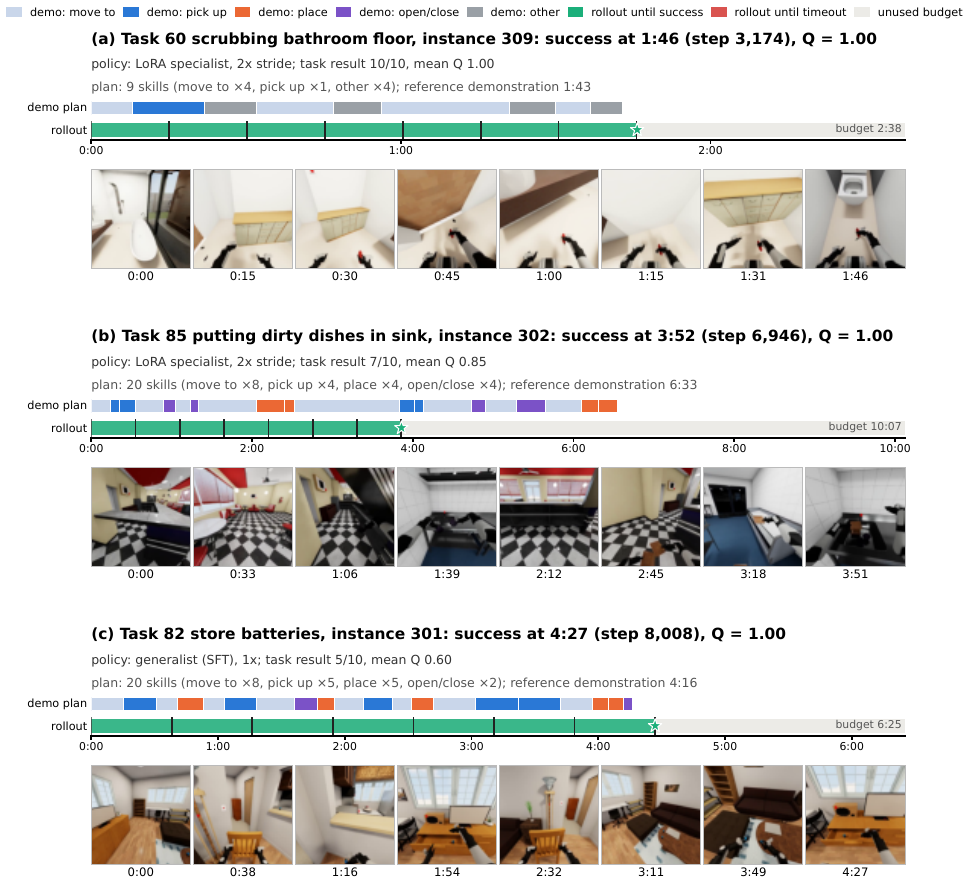}
\caption{Successful rollouts on new 2026 tasks. For each rollout: the reference demonstration's stage
plan (top bar, coloured by skill type) and the rollout (bottom bar, green until success, marked by a
star; grey: unused budget) on the same time axis, with ticks where the eight head-camera frames below
were taken (time stamps in minutes:seconds of simulated time at 30\,Hz).}
\label{fig:2026_success}
\end{figure}

\begin{figure}[p]
\centering
\includegraphics[width=\textwidth]{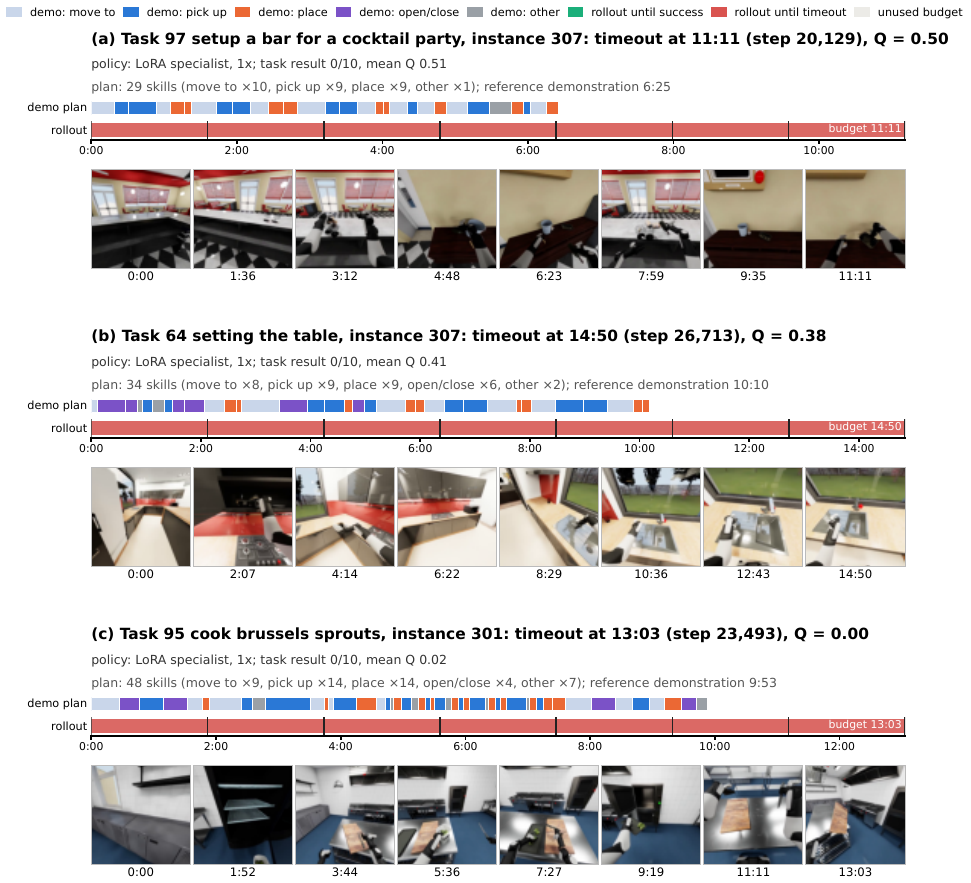}
\caption{Failed rollouts on new 2026 tasks (all three tasks are 0/10), chosen across the range of partial
credit: high (a), medium (b) and none (c), each at an instance close to its task's mean Q-score. Layout as
in Figure~\ref{fig:2026_success}; the rollout bar is red because every failed rollout runs until the
timeout.}
\label{fig:2026_failure}
\end{figure}

On the 50 tasks new in 2026 (IDs 50--99) the submission reaches 30.6\% success and a mean Q-score of
0.468 (\S\ref{sec:results}). Figures~\ref{fig:2026_success} and~\ref{fig:2026_failure} show three
representative successful and three failed rollouts. Outcomes are those of the submitted per-rollout
metrics; frames are taken from the submitted rollout videos (head camera, eight frames evenly spaced over
the rollout). Each rollout is drawn as a time series over its full budget, $1.5\times$ the task's mean
demonstration length, which is where every failed rollout ends. Above it, the stage plan of the task's
reference demonstration (the plan that prompts the generalist, \S\ref{sec:gen}) is drawn on the same
time axis and coloured by skill type. This shows at a glance how long and how many-staged each task is,
and how the rollout's duration compares with a human demonstration.

\paragraph{Successes.} The three successful tasks cover three policy sources. \emph{scrubbing\_bathroom\_floor}
(a 9-skill plan of moves and wipes) is the only task solved on all 10 instances; its LoRA specialist
finishes in about the time of the reference demonstration (1:46 vs.\ 1:43). On
\emph{putting\_dirty\_dishes\_in\_sink} (20 skills, 7/10) the $2\times$ stride shows directly: the LoRA
specialist completes the task at 3:52, well inside a reference demonstration of 6:33 and using 38\% of
the budget; the three failed instances of this task all time out with half of the goal satisfied (Q 0.5).
\emph{store\_batteries} (20 skills, 5/10) is solved by the multi-task generalist itself at $1\times$
stride, close to the reference duration (4:27 vs.\ 4:16).

\paragraph{Failures.} The three failed tasks are all 0/10 and span the range of partial credit.
\emph{setup\_a\_bar\_for\_a\_cocktail\_party} (29 skills) has a mean Q of 0.52 over its instances (up to
0.85): most of its pick-and-place goals are reached, but never all of them within the budget.
\emph{setting\_the\_table} (34 skills, including six door openings and closings) reaches Q 0.38 on the
instance shown; from 10:36 to the timeout, all sampled frames show the robot at the sink.
\emph{cook\_brussels\_sprouts} (48 skills, with pouring, four chopping stages and switching on the stove)
reaches Q 0 on 9 of 10 instances: the robot reaches the cutting board, but the chain of tool use and state
changes that the goal requires is never completed. These failures fit the aggregate picture: over the 50
new tasks the plan length is a strong, if imperfect, predictor of success. All 12 tasks with fewer than
12 skills are solved at least once (52.5\% success), the 3 tasks with 30 or more skills reach 3.3\%, and
the 13 tasks at 0/10 have a median of 21 skills against 14 for the 13 tasks at 5/10 or better. Long
chains compound per-stage failure rates and leave no time to recover, which is also why Q (partial
credit) stays well above success on these tasks (\S\ref{sec:results}).

\end{document}